\pdfoutput=1
\documentclass[11pt,letterpaper]{article}

\usepackage[utf8]{inputenc}
\usepackage[T1]{fontenc}
\usepackage{newtxtext,newtxmath}
\usepackage{microtype}
\usepackage[margin=1in,top=0.95in,bottom=0.95in,headheight=22pt,headsep=14pt]{geometry}
\usepackage{amsmath}
\usepackage{bm}
\usepackage{graphicx}
\usepackage{booktabs}
\usepackage{multirow}
\usepackage{makecell}
\usepackage{tabularx}
\usepackage{array}
\usepackage{caption}
\usepackage{xcolor}
\usepackage{fancyhdr}
\usepackage{titlesec}
\usepackage{algorithm}
\usepackage[noend]{algpseudocode}
\usepackage[numbers,sort&compress]{natbib}
\usepackage{url}
\usepackage[colorlinks=true,
            linkcolor=linkblue,
            citecolor=linkblue,
            urlcolor=linkblue,
            pdftitle={SpecMotion: Toward Open-Ended Robot Motion Control},
            pdfauthor={Banghai Zhang, Borui Xu, Wenyuan Shao, Xiaoyu Ma, Hantao Mei, Lianyu Hu, Zhanxi Wang, Yang Liu}]{hyperref}

\definecolor{linkblue}{RGB}{24,78,140}
\definecolor{accentrule}{RGB}{40,56,78}
\definecolor{mutedtext}{RGB}{90,98,110}
\definecolor{abstractbg}{RGB}{247,249,252}

\titleformat{\section}
  {\normalfont\large\bfseries}
  {\thesection}{0.6em}{}
\titlespacing*{\section}{0pt}{1.5ex plus 0.4ex minus 0.2ex}{0.8ex plus 0.15ex}

\titleformat{\subsection}
  {\normalfont\normalsize\bfseries}
  {\thesubsection}{0.6em}{}
\titlespacing*{\subsection}{0pt}{1.2ex plus 0.3ex minus 0.15ex}{0.5ex plus 0.1ex}

\renewcommand{\headrulewidth}{0.4pt}
\renewcommand{\headrule}{\hbox to\headwidth{\color{black!15}\leaders\hrule height \headrulewidth\hfill}}
\fancypagestyle{plain}{
  \fancyhf{}
  \fancyfoot[C]{\footnotesize\textcolor{mutedtext}{\thepage}}
  \renewcommand{\headrulewidth}{0pt}
}

\algrenewcommand\algorithmicrequire{\textbf{Input:}}
\algrenewcommand\algorithmicensure{\textbf{Output:}}
\makeatletter
\renewcommand{\ALG@name}{Algorithm}
\makeatother

\newcommand{\tabnote}[1]{%
  \par\vspace{5pt}
  \begin{minipage}{\linewidth}
    \footnotesize\textcolor{black!75}{\textit{Note:} #1}
  \end{minipage}%
}
\newcommand{\fignote}[1]{%
  \par\vspace{4pt}
  \begin{minipage}{\linewidth}
    \footnotesize\textcolor{black!75}{\textit{Note:} #1}
  \end{minipage}%
}

\begin{document}
\thispagestyle{plain}

\begin{center}
  \rule{\linewidth}{1.2pt}\\[10pt]
  {\LARGE\bfseries SpecMotion: Toward Open-Ended Robot Motion Control\par}
  \vspace{10pt}
  \rule{\linewidth}{0.5pt}\\[14pt]

  {\normalsize
    \textbf{Banghai Zhang}\textsuperscript{1,2,*},\quad
    \textbf{Borui Xu}\textsuperscript{3,*},\quad
    \textbf{Wenyuan Shao}\textsuperscript{3},\quad
    \textbf{Xiaoyu Ma}\textsuperscript{2},\\[3pt]
    \textbf{Hantao Mei}\textsuperscript{2,$\dagger$},\quad
    \textbf{Lianyu Hu}\textsuperscript{2,$\dagger$},\quad
    \textbf{Zhanxi Wang}\textsuperscript{1,$\dagger$},\quad
    \textbf{Yang Liu}\textsuperscript{2}\par
  }
  \vspace{9pt}

  {\small
    \textsuperscript{1}School of Mechanical Engineering, Northwestern Polytechnical University, Xi'an, China\\[2pt]
    \textsuperscript{2}College of Computing and Data Science, Nanyang Technological University, Singapore\\[2pt]
    \textsuperscript{3}School of Electrical and Electronic Engineering, Nanyang Technological University, Singapore\par
  }
  \vspace{6pt}

  {\footnotesize\textcolor{mutedtext}{
    \textsuperscript{*}Equal contribution.\qquad
    \textsuperscript{$\dagger$}Corresponding authors.
  }\par}
\end{center}
\vspace{8pt}

\begin{center}
  \begin{minipage}{0.94\linewidth}
    \begin{center}
      {\normalsize\bfseries Abstract}
    \end{center}
    \vspace{-4pt}
    \noindent\small
    Recent advances in embodied intelligence have substantially improved multi-task manipulation. Open-ended applications, however, involve tasks and scenarios that cannot be exhaustively specified in advance. Robots must therefore be able to formulate and jointly execute new motion requirements autonomously. Existing vision-language-action (VLA) and world-action models (WAMs) struggle to generalize reliably to motions beyond their training distributions. Recent Robot-Use Agents (RUAs) leveraging vision-language models (VLMs) have substantially expanded robots' ability to formulate and execute motion demands. However, existing interfaces still rely heavily on predefined skills, programmatic control, or specific motion representations, making it difficult to uniformly specify objectives and constraints across different controlled entities and physical quantities, or to adjust them continuously during execution. To further extend the generalization capability of foundation models to robot motion control, we propose \textbf{SpecMotion}, an open-ended motion control framework built around parameterized motion specifications (PMS). Through unified motion representation and execution mechanisms, SpecMotion allows diverse control objectives and constraints to be combined on demand and executed continuously. PMS uses a six-dimensional structure to specify and combine fine-grained behaviors. The solver coordinates individual specifications through a common evaluation interface and receding-horizon optimization. Hierarchical motion refinement (HMR) uses per-specification execution residuals to adjust internal solver targets through rule-based compensation and triggers VLM-based reconstruction of the specifications and their temporal organization when local adjustments cease to improve execution. Experiments show that SpecMotion enables VLMs to autonomously specify and execute complex sets of control objectives in a zero-shot setting. Specifically, it achieves a goal success rate 43 percentage points higher than that of the strongest baseline in complex open-ended tasks, while demonstrating strong cross-task and cross-scene adaptability on public manipulation benchmarks. Real-robot experiments further validate the system's support for fine-grained contact manipulation, multi-part coordinated control, and newly introduced constraints during execution.
  \end{minipage}
\end{center}
\vspace{8pt}

\section{Introduction}
\label{sec:intro}

As robots become increasingly adaptable across manipulation tasks, embodied intelligence has attracted considerable attention in service and industrial applications. Reinforcement learning and imitation learning have established the foundations of data-driven robot control~\citep{luo2025precise,chen2025conrft,jiang2025streaming}. Building on these foundations, general-purpose approaches to embodied intelligence, such as vision-language-action (VLA) models~\citep{zitkovich2023rt2,kim2025openvla} and world-action models (WAMs), have advanced rapidly. By learning relationships among vision, language, and actions from large-scale multi-task robot data, these models have expanded the range of tasks and environments robots can handle~\citep{wu2025robomind,mu2025robotwin,black2025pi05}. However, the motion generation capability of such generalist models remains bounded by the coverage of their training data; when an open-ended task imposes novel motion requirements outside this distribution, they struggle to synthesize and reliably execute the corresponding motions on demand.

To enhance robots' ability to autonomously formulate motions in open-ended tasks, researchers have recently begun exploring Robot-Use Agent (RUA) approaches in which VLMs participate in robot control at inference time. Existing RUA methods, through skill invocation, motion command generation, and physical target solving, have substantially enhanced the ability of VLMs to autonomously formulate and execute robot motions. However, existing motion interfaces rely on specific forms of representation and execution, limiting which controlled entities and physical attributes can be specified and how they can be combined. Open-ended tasks may require simultaneous control of position, velocity, acceleration, and contact force at different controlled entities, including joints, end effectors, and designated points on links. Individual constraints may also need to be adjusted continuously as execution progresses. Consider writing at high speed in a confined workspace. The robot must simultaneously control the pen-tip position, motion speed, and contact force while adjusting its arm posture to avoid collisions with the surrounding environment. If insufficient contact force makes the writing difficult to see, the robot must adjust the contact force alone while preserving all other objectives. Existing methods primarily address specific motion primitives or task-related physical targets. These methods provide limited support for expressing objectives and constraints---along with the associated temporal semantics and constraint hierarchies---across different robot parts and physical attributes within a unified representation. Moreover, they lack the capability to continuously coordinate and adjust multiple motion requirements during execution. Therefore, when facing open-ended tasks, robots require open-ended motion control capabilities: (1)~autonomously formulating diverse control objectives, constraints, and their combinations on demand within a unified motion representation; and (2)~continuously executing and refining these specifications individually.

To this end, we propose SpecMotion, an open-ended motion control framework built around parameterized motion specifications (PMS). Through unified motion representation and execution mechanisms, SpecMotion enables a VLM to flexibly control robots and further extend its generalization capability to motion control, thereby autonomously handling complex motion requirements in open-ended tasks in a zero-shot setting.

SpecMotion incorporates three core designs. (1)~\textbf{Parameterized Motion Specification (PMS)}: Each motion specification is defined along six dimensions: Controlled Entity, Reference Basis, Physical Attributes, Goal Semantics, Hierarchy of Constraints, and Temporal Semantics. This common structure allows open-ended controlled entities and their physical attributes to be parameterized and combined flexibly. (2)~\textbf{Unified Motion Solving}: Different motion specifications are compiled into a unified specification evaluation interface, coordinating individual control demands within a single receding-horizon solving process. (3)~\textbf{Hierarchical Motion Refinement (HMR)}: HMR reuses the specification evaluation interface from the solving stage to compute per-specification execution residuals and adjusts the corresponding internal solver targets item by item. When local compensation ceases to improve execution, HMR triggers VLM-based reconstruction of the specifications and their temporal organization.

We design five categories of complex open-ended tasks, together with public manipulation benchmarks, ablation studies, and real-robot experiments, to evaluate SpecMotion's motion control capabilities. Experimental results show that SpecMotion enables VLMs to autonomously formulate and execute complex motion requirements in a zero-shot setting. In complex open-ended tasks, it achieves a goal success rate 43 percentage points higher than that of the strongest baseline, while demonstrating strong adaptability across tasks and scene perturbations on public benchmarks. Furthermore, ablation studies validate the effectiveness of each core design in jointly executing and continuously adjusting diverse control demands; specifically, HMR improves the fault recovery rate by 42.7 percentage points over direct VLM replanning and reduces VLM calls by 36.3\% compared with VLM local compensation while maintaining a comparable recovery rate. Real-robot experiments further validate the system's support for fine-grained contact manipulation, multi-part coordinated control, and newly introduced constraints.

\section{Related Work}
\label{sec:related}

Open-ended manipulation requires robots to formulate novel combinations of motion demands at inference time and continuously satisfy them under physical uncertainty. Despite rapid advances in robot learning and foundation-model control, existing methods remain constrained by two coupled bottlenecks: \emph{representational expressiveness}---whether diverse controlled entities, reference frames, physical attributes, and constraint priorities can be composed and edited within a unified schema---and \emph{continuous physical grounding}---whether heterogeneous concurrent requirements can be jointly solved and refined item by item during execution. We organize prior work along these two dimensions, examining how representational abstractions govern what high-level models can specify (Section~\ref{sec:related-repr}) and how grounding and feedback mechanisms govern what low-level controllers can reliably execute and adapt (Section~\ref{sec:related-grounding}).

\subsection{Motion Representation}
\label{sec:related-repr}

Historically, robot motion has been organized through two contrasting paradigms: explicit task structures and data-driven policy learning. Explicit structures---including finite state machines, behavior trees (increasingly synthesized with LLMs)~\citep{iovino2025btfsm,zhang2025codebt,ao2025llmbt}, and task-and-motion planning (TAMP)~\citep{shen2025cutamp}---encode control logic through predefined symbolic states, modular transitions, or geometric operators. Conversely, data-driven methods such as multi-objective reinforcement learning~\citep{munn2026scalable} and flow-matching imitation learning~\citep{jia2026actionflow} internalize continuous control mappings from reward signals or expert demonstrations. Although these paradigms differ fundamentally in interpretability and adaptability, they share a common representational bottleneck for open-ended control: requirements are fixed prior to deployment, either as rigid task templates or as weights bound to training objectives and data distributions, leaving little room to compose unforeseen constraints on demand.

Foundation models have sought to overcome narrow task boundaries primarily through distributional scaling. Multi-task generalist policies~\citep{ghosh2024octo}, large-scale randomized data generation~\citep{chen2026robotwin2}, video-adapted visuomotor policies~\citep{kim2026cosmos}, and world-action models (WAMs) that jointly predict future world states and actions~\citep{ye2026dreamzero,yu2026openwam} substantially broaden task and scene generalization. However, across these end-to-end architectures, language serves primarily as a high-level conditioning signal rather than an explicit, editable motion interface: concrete kinematics and contact behaviors remain governed by learned action priors. Indeed, recent investigations into inference-time policy steerability~\citep{chen2026steerable,chen2026resteer} confirm that redirecting generalist policies to honor novel physical constraints at test time remains difficult without explicit representational hooks.

To give vision-language models (VLMs) direct control over motion at inference time, recent research has turned to explicit intermediate representations, which trade off abstraction level against physical granularity. At the coarsest level, skill-sequencing interfaces~\citep{huh2026homebody,tie2025manual2skill} expose high-level action primitives and target objects, encapsulating exact poses, speeds, contact forces, and arm configurations inside opaque low-level skills. Finer spatial grounding is achieved by geometric and visual abstractions---such as visual affordance points~\citep{fang2024moka,yuan2025robopoint}, 3D value maps and relational keypoint constraints~\citep{huang2023voxposer,huang2025rekep}, and visual action sketches~\citep{tan2026actionsketcher}---which allow zero-shot spatial target specification, yet remain predominantly geometric and centered on the end effector rather than non-geometric attributes (e.g., contact force or speed profiles) or arbitrary robot links. More recently, agentic and editable interfaces have moved closer to direct motion authoring, including VLM-generated motion primitives and pose increments~\citep{guo2026robodawn,li2026motormind,yi2026easg}, spatial-target and trajectory programs~\citep{lee2026robotuse,chen2026amp1}, and language-editable or structured intermediate representations~\citep{lee2026flex,tang2026seam}. While these representations progressively broaden VLM controllability, they typically bind goals to a narrow set of controlled entities, physical quantities, or task-specific editing spaces, lacking explicit separation between physical referents, constraint priorities, and temporal activation. In contrast, SpecMotion's six-dimensional parameterized motion specification (PMS) decouples controlled entities, reference bases, and heterogeneous physical attributes from goal semantics, constraint hierarchies, and temporal semantics, enabling VLMs to freely compose and independently edit concurrent multi-part objectives within a single unified schema.

\subsection{Motion Grounding}
\label{sec:related-grounding}

Translating high-level representations into continuous physical motion follows two primary grounding routes: explicit optimization over symbolic or programmatic objectives, and learned modality-specific execution interfaces. Along the optimization route, language-to-reward synthesis~\citep{yu2023l2r} maps instructions into scalar reward functions for model-predictive control, constraint-satisfaction TAMP~\citep{curtis2025proc3s} solves long-horizon geometric and symbolic feasibility, and receding-horizon sampling solvers such as CoRAL and OaP~\citep{cicek2026coral,lu2026oap} execute LLM-generated contact targets or editable cost programs. While explicit solvers naturally support test-time adaptation without retraining, existing interfaces generally formulate task-specific cost functions and aggregate competing terms through flat weighted sums. Consequently, heterogeneous physical quantities lack a uniform per-requirement satisfaction metric, and improvements in secondary objectives can inadvertently offset violations of safety-critical limits.

Along the learned execution route, specialized visuomotor and dynamics interfaces ground high-level cues directly into physical actions. Contact-centric approaches incorporate force or tactile modalities through visual-force goal prediction, force-aware mixture-of-experts VLAs, and slow-fast visuotactile diffusion policies~\citep{collins2024forcesight,yu2025forcevla,xue2025rdp}, whereas visual-motion and dynamics-based interfaces bridge optical flow, video predictions, or whole-body references to motor commands via cross-domain visuomotor translators, inverse dynamics models, or differentiable world models~\citep{xu2025flow,li2026vera,liao2026supermimic}. Although these methods achieve high physical fidelity within their intended modalities, their grounding logic is tightly coupled to pretrained architectures and fixed input--output semantics, making it difficult to introduce, prioritize, or jointly satisfy arbitrary combinations of newly specified link, kinematic, and force constraints online. In contrast, SpecMotion compiles every PMS entry into a common normalized residual evaluation interface and coordinates heterogeneous requirements inside a single receding-horizon MPPI solver whose batch-adaptive tiered aggregation strictly enforces hard-over-soft constraint hierarchies.

Finally, reliable physical grounding under modeling errors and contact uncertainty requires closed-loop execution feedback and online refinement. Prior efforts fall largely into two regimes: human-in-the-loop language corrections~\citep{shi2024yell}, which allow on-the-fly behavioral steering but depend on continuous external supervision, and autonomous failure monitors---leveraging constraint-aware visual code~\citep{zhou2025cam}, failure-reasoning VLMs~\citep{duan2025aha}, or plan-execution misalignment detectors~\citep{guo2024doremi}---which detect execution anomalies and trigger discrete high-level recovery. Because these mechanisms operate primarily at the level of binary failure detection or stage-wide replanning, they neither isolate persistent quantitative bias on individual requirements nor adjust low-level execution targets without incurring repeated high-level replanning overhead. By reusing the unified specification evaluation interface at runtime, SpecMotion's hierarchical motion refinement (HMR) separates continuous, sensitivity-guided rule-based target compensation for local physical deviations from residual-driven VLM reconstruction when the active specification set becomes structurally infeasible.

\section{Method}
\label{sec:method}

\subsection{System Overview}
\label{sec:method-overview}

The system takes natural-language task instructions, continuously updated robot states, and scene observations as input. At each control cycle, SpecMotion outputs joint velocity references along with selected force feedforward terms to the low-level controller through its unified motion solver. Motion requirements in open-ended tasks typically involve the poses, velocities, contact forces, and spatial relationships of different robot parts, and the target conditions and activation timing of individual motion requirements can be updated as task demands and environment states change. To execute these requirements coherently, the system organizes them into composable, evaluable parameterized motion specifications (PMS) and coordinates them through a unified joint reference velocity sequence.

\begin{figure}[t]
  \centering
  \includegraphics[width=\linewidth]{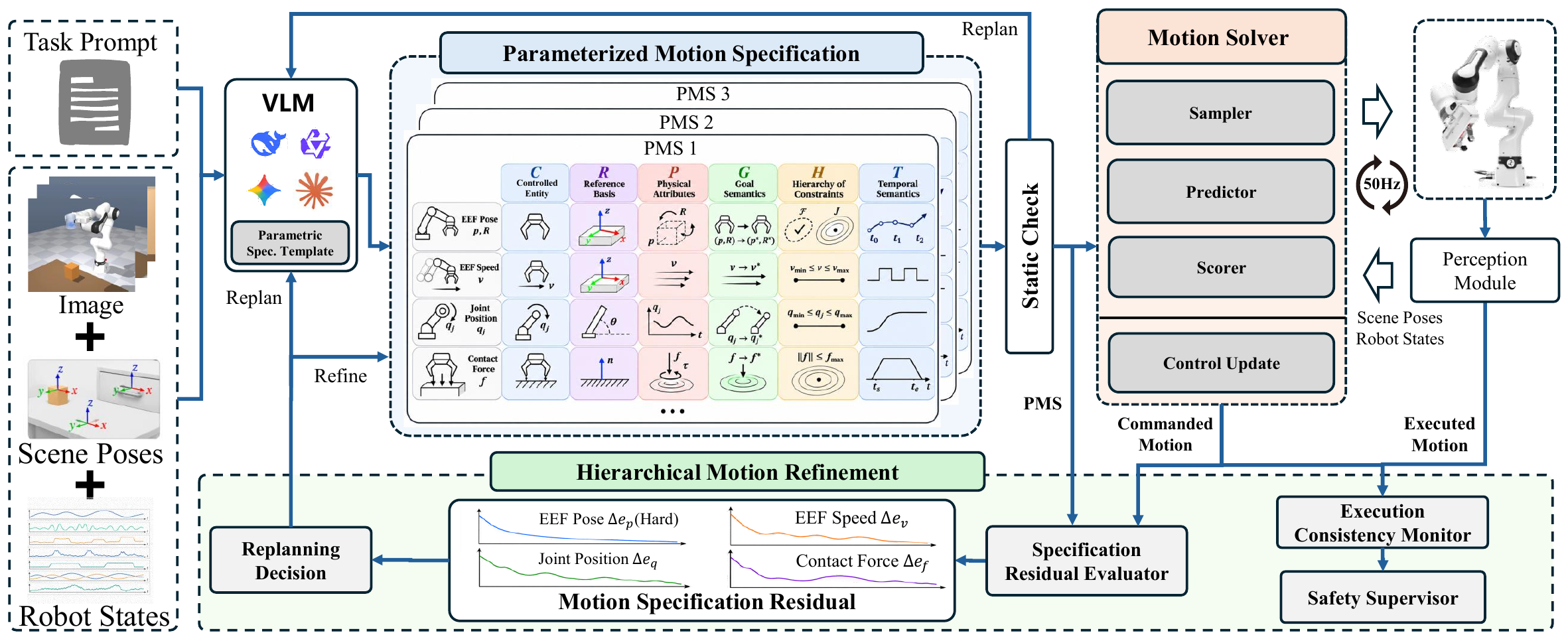}
  \caption{System framework of SpecMotion.}
  \label{fig:framework}
\end{figure}

As shown in Fig.~\ref{fig:framework}, SpecMotion is an open-ended motion control framework driven by a vision-language model (VLM) and composed of three core modules: PMS, a unified motion solver, and hierarchical motion refinement (HMR). Given the task instruction and current observations, the VLM generates multi-stage motion specifications. Before execution, the system verifies their structural completeness, resolves their controlled entities and reference bases, and checks that the associated physical quantities are evaluable. Validated specifications are then activated according to their temporal conditions. Within a shared prediction loop, the unified motion solver evaluates individual specifications and solves them jointly, generating joint velocity references and force feedforward terms for the low-level controller. Concurrently, HMR tracks per-specification execution residuals via the specification evaluation interface and adjusts the internal solver targets of applicable continuous specifications. Finally, the Replanning Decision module monitors residual histories, task progress, and solver states to determine when to trigger VLM-based reconstruction of the motion specifications and their temporal organization.

\subsection{Parameterized Motion Specification}
\label{sec:method-pms}

Motion requirements in open-ended tasks must identify the controlled entities, reference bases, and target conditions, as well as specify priorities and activation intervals when multiple requirements execute concurrently. For example, writing in a confined space simultaneously involves constraints on the pen-tip trajectory, motion velocity, surface contact force, and safety clearance between a joint and the overhead panel. To specify and combine these requirements individually, we use six-dimensional parameterized motion specifications to describe their physical referents, goal conditions, and execution organization. The motion specifications active at time $t$ form the active specification set $M_t = \{m_1, m_2, \ldots, m_{N_t}\}$, where specification $i$ is defined as follows:
\begin{equation}
  m_i = \langle C_i, R_i, P_i, G_i, H_i, T_i \rangle
  \label{eq:pms}
\end{equation}
Here, $C_i$ (Controlled Entity) identifies a controlled joint or a local point, axis, or surface on a link; $R_i$ (Reference Basis) specifies the reference object or coordinate frame and its relative tracking relationship; and $P_i$ (Physical Attributes) specifies the physical quantity to control, such as position, orientation, velocity, angle, or contact force. Meanwhile, $G_i$ (Goal Semantics) describes fixed-value, interval, trajectory, and time-varying goals; $H_i$ (Hierarchy of Constraints) defines the constraint hierarchy; and $T_i$ (Temporal Semantics) defines activation intervals and triggering conditions. Together, $C_i$, $R_i$, and $P_i$ determine the physical quantity to evaluate. $G_i$ defines its satisfaction condition, while $H_i$ and $T_i$ govern how it coordinates with concurrent specifications. Because each specification is decoupled, individual parameters can be modified independently. For example, adjusting pen pressure requires updating only the contact-force target while leaving all other specifications intact.

Because motion specifications span diverse physical quantities and target conditions, a common evaluation scheme is needed to measure the satisfaction degree of each item. To this end, we design a unified specification evaluation interface that extracts the physical quantity of each specification from predicted or measured robot states and derives per-specification residuals $e_i$ in a standardized format for the unified motion solver and HMR:
\begin{equation}
  \begin{cases}
    y_i(t) = \varphi_i(s(t);\, C_i, R_i, P_i), & \bar{y}_i = S_i\bigl(\{y_i(t)\}_{t \in W_i}\bigr) \\[3pt]
    e_i = \rho_i(\bar{y}_i;\, G_i), & G_i = \bigl(\mathrm{type},\, z_i(t)\text{ or }[l_i, u_i],\, \tau_i\bigr)
  \end{cases}
  \label{eq:eval_interface}
\end{equation}
Here, $s(t)$ denotes the robot state at time $t$; during planning it uses the solver-predicted $\hat{s}(t)$, while during execution it uses the measured $s(t)$. The function $\varphi_i$ computes the physical quantity to evaluate from the controlled entity, reference basis, and physical attributes. $W_i$ is the specification evaluation window, and $S_i$ defines the window statistic (e.g., mean or peak). $G_i$ specifies the goal type, target value or bounds, and tolerance, from which $\rho_i$ computes the per-specification residual. Fixed-value goals use normalized deviations, and upper- and lower-bound constraints use normalized bound exceedances, with $|e_i| \le 1$ uniformly used as the criterion for specification satisfaction.

This evaluation interface preserves the physical semantics of diverse motion specifications while enabling them to enter unified solving as independent terms. The same interface assesses both candidate trajectories and actual execution, computing predicted and measured per-specification residuals, respectively, to inform solver scoring and HMR adjustment.

Overall, PMS represents VLM motion requirements as readable, editable, and item-wise evaluable structured specifications, providing a basis for continuous execution; its parameterization and composition mechanisms enable VLMs to exert fine-grained control over multiple physical attributes across different robot parts. Moreover, because specification definitions are relatively decoupled from high-level models and execution processes, the same specification framework can be adapted across different models and robot embodiments.

\subsection{Unified Motion Solving}
\label{sec:method-solver}

Parameterized motion specifications can represent open-ended combinations of motion requirements, yet diverse objectives and constraints must be executed through the same sequence of joint control commands; thus, individual control targets may interact with or even conflict with one another during execution. To coordinate them, the solver executes a unified forward-prediction and specification-evaluation loop, using joint velocity references and contact-direction force feedforward terms as decision variables. Both inputs are rolled out through a forward prediction model to forecast the kinematic states and contact responses of candidate trajectories, after which the specification evaluation interface computes the predicted residual for each specification.

For the candidate predicted trajectory $\hat{X}^{(k)}$ of candidate $k$, the specification evaluation interface computes the predicted residual of specification $i$ at each prediction step. The residual is normalized by the specification scale $\sigma_i$, processed by the corresponding evaluation function, and aggregated over the specification's active interval to obtain its \textbf{individual specification score} $c_i^{(k)}$. Continuously active goals accumulate scores at each time step, whereas terminal goals are evaluated only at the end of the prediction window. Specification scales are used for planning scores, while specification tolerances are used for execution evaluation and for HMR.

To coordinate different constraint levels, the solver partitions candidate scores into three groups: ordinary objectives and fixed soft constraints $A_k$, specification hard-constraint violations $B_k$, and fixed hard-constraint violations $V_k$. Higher-level violations are then progressively amplified using the score ranges within the current candidate batch:
\begin{equation}
  \begin{aligned}
    S_k &= A_k + \Delta(A) B_k, &\qquad J_k &= S_k + \Delta(S) V_k, \\
    \Delta(A) &= \max_k A_k - \min_k A_k + 1, &\qquad \Delta(S) &= \max_k S_k - \min_k S_k + 1.
  \end{aligned}
  \label{eq:tiered_score}
\end{equation}
Here, $S_k$ denotes the intermediate cost incorporating specification hard constraints, and $J_k$ is the final aggregate cost, where lower values indicate better candidates. All scores are normalized, and $\Delta(A)$ and $\Delta(S)$ respectively take the difference between the maximum and minimum values of $A_k$ and $S_k$ in the current batch plus one, so as to amplify the influence of higher-level constraint violations on the aggregate score. This tiered aggregation strictly prioritizes fixed hard limits, followed by specification hard constraints, and finally ordinary objectives.

After computing the aggregate candidate scores, the solver uses the exponentially weighted sampling update of MPPI~\citep{cicek2026coral,kim2025mppi}. It computes the effective sample size (ESS) of the candidate weights for each preset temperature and selects the temperature whose ESS is closest to the target proportion. It then updates the control node sequence accordingly. The first segment of the updated sequence serves as the current control reference, while the remaining nodes initialize the next control cycle. Algorithm~\ref{alg:solver} summarizes the solving procedure for a single control cycle.

\begin{algorithm}[t]
  \caption{Unified Motion Solving (Single Receding-Horizon Control Cycle)}
  \label{alg:solver}
  \begin{algorithmic}[1]
    \Require active specification set $\bm{M}_t$, state $s(t)$, control nodes from the previous cycle $U_{t-1}$, compensation amounts $\{d_i\}$
    \Ensure control reference $u_t^{\mathrm{ref}}$ (including applicable force feedforward), updated control nodes $U_t$
    \State $U \leftarrow \operatorname{Shift}(U_{t-1}, s(t))$
    \For{each sampling update}
      \For{\textbf{each} $U^{(k)}$ \textbf{in} $\operatorname{GenerateCandidates}(U)$}
        \State $\hat{X}^{(k)} \leftarrow \operatorname{Predict}(s(t), U^{(k)})$
        \State $c_i^{(k)} \leftarrow \operatorname{SpecScore}(\hat{X}^{(k)}, m_i, d_i, \sigma_i)$, \textbf{for all} $m_i \in \bm{M}_t$
        \State $J_k \leftarrow \operatorname{TieredScore}(\{c_i^{(k)}\}, \{H_i\}, \hat{X}^{(k)})$
      \EndFor
      \State $\lambda \leftarrow \operatorname{ESSSelect}(\{J_k\})$
      \State $U \leftarrow \operatorname{MPPIUpdate}(U, \{U^{(k)}, J_k\}, \lambda)$
    \EndFor
    \State $u_t^{\mathrm{ref}} \leftarrow \operatorname{FirstSegment}(U)$; \quad $U_t \leftarrow U$
    \State \Return $(u_t^{\mathrm{ref}}, U_t)$
  \end{algorithmic}
\end{algorithm}

Operating at 50~Hz, the unified motion solver solves the active specification set in a receding-horizon manner, coordinates multiple motion requirements through per-specification evaluation, and continuously updates joint velocity references. Whenever the specifications or their temporal schedule change, the solver updates candidate evaluation and trajectory optimization accordingly. In parallel, the perception module updates robot states, surrounding objects, and contact feedback in real time, supplying up-to-date state estimates for dynamic reference tracking and motion prediction so that the solver can respond promptly to changing targets and scene conditions.

\subsection{Hierarchical Motion Refinement}
\label{sec:method-hmr}

Although the unified motion solver continuously generates joint velocity references and force feedforward terms, physical execution remains subject to contact-modeling errors, calibration errors, and friction variations, which can induce persistent execution deviations in some motion specifications. Furthermore, the solver may become trapped in local optima, or the VLM-generated specifications and their temporal organization may become misaligned with evolving physical conditions, leaving requirements unsatisfied over extended periods. To address these issues, we introduce hierarchical motion refinement (HMR), which applies rule-based compensation driven by per-specification execution residuals and triggers VLM-based specification reconstruction when the active specification set can no longer be executed effectively.

HMR first computes per-specification execution residuals through the specification evaluation interface to identify unsatisfied requirements. It then compensates for persistent deviations by adjusting the corresponding internal solver targets according to predefined rules, progressively driving the executed motion toward the original targets. For instance, if the pen-tip contact force remains below its target, HMR can raise the internal solver target of the contact-force specification, prompting the solver to regenerate joint velocity references and corresponding force feedforward terms accordingly.

Motion specification handling is divided into planning and execution stages. Let $z_i$ denote the original target of specification $i$, and let $d_i$ be its compensation offset. The internal target used during planning is then $\tilde{z}_i = z_i + d_i$. During execution, per-specification execution residuals are still computed against the original specification targets to evaluate how effectively rule-based compensation improves actual motion. Changes in internal solver targets do not necessarily produce equal changes in measured responses. HMR therefore records compensation amounts and measured physical quantities in consecutive compensation windows to estimate local sensitivity. Let $z_{i,\mathrm{aim}}$ denote the reference value corresponding to the original specification target $z_i$ in the current compensation window, and update the compensation amount according to the discrepancy between this reference value and the measured result:
\begin{equation}
  \begin{aligned}
    b_i^{j} &= \frac{y_i^{j} - y_i^{j-1}}{d_i^{j} - d_i^{j-1}}, \\[5pt]
    d_i^{j+1} &= \operatorname{clip}\!\left(d_i^{j} + \operatorname{clip}\!\left(\frac{z_{i,\mathrm{aim}} - y_i^{j}}{b_i^{j}},\, -\Delta_i,\, \Delta_i\right),\, -d_{i,\max},\, d_{i,\max}\right)
  \end{aligned}
  \label{eq:hmr_comp}
\end{equation}
Here, $j$ indexes the compensation window, $y_i^{j}$ is the statistic of the measured physical quantity within that window, and $b_i^{j}$ describes the local effect of changes in compensation on the measured outcome. $z_{i,\mathrm{aim}}$ is the reference value of the original specification target in the current window. For example, if increasing compensation by 0.5~N raises the contact force by 0.4~N, the estimated local sensitivity is 0.8. The two clipping operations limit the adjustment in one step to $\Delta_i$ and the accumulated compensation to $d_{i,\max}$, respectively. Rule-based compensation for a specification stops when the change in compensation between consecutive windows is insufficient, or when the estimated local sensitivity approaches zero or exhibits an abnormal response direction.

Building on rule-based compensation, the system assesses its effectiveness from per-specification execution residuals and their trends. HMR normalizes these residuals by their respective tolerances and aggregates them into an overall residual, providing the basis for replanning decisions.

Replanning Decision assesses whether the current motion can still be executed effectively based on per-specification residual histories, task progress, and solver states. When rule-based compensation fails to improve residuals, conflicting motion requirements persist, the solver stagnates locally, or environmental changes render the current specification set infeasible, the system triggers the VLM to reconstruct the motion specifications and their temporal organization for the current and subsequent stages. The VLM completes the reconstruction based on the relevant specifications, execution residual trends, and scene states, and the updated specifications re-enter the unified solver after passing static checks.

HMR enables the execution system to continuously adjust the internal solver targets of relevant specifications based on per-specification execution residuals. When rule-based compensation can no longer improve execution, HMR triggers VLM reconstruction of the motion specifications and their temporal organization, thereby resolving execution difficulties caused by solver local optima or mismatches between the original motion plan and the current scene. This mechanism enhances the continuous execution and per-specification adjustment of multiple constraints and objectives while reducing VLM calls induced by local execution deviations.

\section{Experiments}
\label{sec:exp}

This section evaluates SpecMotion's ability to formulate, combine, and continuously execute diverse control objectives in open-ended tasks through complex open-ended task experiments, public manipulation benchmark experiments, ablation studies, and real-robot experiments. Pretrained VLMs are queried via API to generate motion specifications directly, without task-specific policy training or VLM fine-tuning. To assess both motion representation and continuous physical grounding, we structure our evaluation around four research questions. \textbf{RQ1}: Can PMS represent combinations of motion requirements across distinct controlled entities, reference bases, and physical attributes, and can the unified motion solver execute them jointly? \textbf{RQ2}: Can SpecMotion integrate directly with different pretrained VLMs to enable autonomous motion generation and execution across manipulation tasks? \textbf{RQ3}: What are the respective contributions of per-specification editability, constraint hierarchies, and hierarchical evaluation in PMS, as well as per-specification feedback, cross-round history, and hierarchical refinement in HMR? \textbf{RQ4}: Can SpecMotion accommodate open-ended task requirements on real robotic hardware?

\subsection{Experimental Setup}
\label{sec:exp-setup}

Our evaluation spans five categories of complex open-ended tasks, the LIBERO and LIBERO-PRO manipulation benchmarks, component ablations, and real-robot validation. Below, we detail the task suites, model and platform configurations, baselines, and evaluation metrics.

\paragraph{Task setup.}
To evaluate SpecMotion's ability to express and execute open-ended motion requirements, we design five complex open-ended task categories spanning diverse controlled entities, physical attributes, and compositional structures. For each category, 100 valid scene configurations are generated from random seeds, and all methods are evaluated in paired trials under identical scene configurations. Specifically, T1 controls the robot end effector to reach a specified pose while satisfying joint limits and link-clearance constraints. T2 controls the robot to transport a cup along a specified path with a designated orientation and segment-wise speeds. T3 controls the trajectory, orientation, and contact force of a wiping tool in a confined workspace while satisfying link-clearance constraints. T4 controls the pen-tip trajectory, tool orientation, writing speed, and contact force in a confined workspace while constraining the spatial position of robot joints. T5 uses a moving sheet of paper as the reference basis to control the pen-tip trajectory, orientation, speed, and contact force. In addition, we select 5 tasks each from LIBERO and LIBERO-PRO to evaluate SpecMotion's adaptability on public benchmark tasks, and design 3 complex open-ended tasks on a real robot to validate SpecMotion's motion control capability in physical environments.

\paragraph{Models and experimental platforms.}
Simulation experiments are conducted in MuJoCo using three robotic arms---Franka FR3, iiwa 14, and xArm7---to evaluate SpecMotion's cross-embodiment adaptability. To evaluate SpecMotion's cross-model adaptability, multiple pretrained models are employed: Gemini Flash models are used for the five complex open-ended task categories, Gemini-family models and deepseek-v4.1-flash for ablation studies, claude-haiku-5-5 for public manipulation benchmark tasks, and deepseek-v4.1-flash for real-robot experiments. Across all experiments, a total of 468,000 VLM calls are made. After each model outputs parameterized motion specifications, SpecMotion updates joint velocity reference sequences across different robot embodiments at 50~Hz via the unified motion solver and sends selected force feedforward terms to the low-level actuator. Real-robot experiments are conducted on a Franka FR3 platform.

\paragraph{Comparison methods.}
Motion representations are obtained from two sources. First, human experts author PMS and motion representations conforming to each baseline interface based on task specifications, to evaluate how well different representations express and execute known combinations of motion requirements. Second, pretrained VLMs generate the corresponding motion representations from task instructions, robot states, and scene observations to evaluate overall execution performance after autonomous motion formulation. Baselines include CoRAL\textsuperscript{$\dagger$}, L2R\textsuperscript{$\dagger$}, and FSM\textsuperscript{$\dagger$}. CoRAL\textsuperscript{$\dagger$}~\citep{cicek2026coral} follows CoRAL's weighted motion-target representation and evaluation scheme; Scaled CoRAL\textsuperscript{$\dagger$}~\citep{cicek2026coral} adds normalization scales and is used only in the motion representation editing ablation. L2R\textsuperscript{$\dagger$}~\citep{yu2023l2r} uses a parameterized motion interface, while FSM\textsuperscript{$\dagger$}~\citep{iovino2025btfsm} organizes actions via state and stage-transition rules. The dagger ($\dagger$) denotes experimental configurations adapted to a common execution platform following each baseline's interface form, rather than the original complete systems.

\paragraph{Evaluation metrics.}
For complex open-ended tasks, our primary metric is the Joint Satisfaction Rate (JSR), defined as the fraction of episodes in which the task goal is achieved and all active motion specifications are satisfied simultaneously. Goal Success Rate (GSR) measures completion of the final task goal alone, while Per-Specification Satisfaction Rate (PSR) evaluates execution accuracy by specification type. Public manipulation benchmarks are evaluated using standard task Success Rate (SR). Finally, the ablation studies report editing score, attribution accuracy, unintended edit rate, constraint violations, fault recovery rate, refinement rounds, and VLM invocation overhead.

\subsection{Complex Open-Ended Task Experiments}
\label{sec:exp-open}

\begin{figure}[t]
  \centering
  \includegraphics[width=\linewidth]{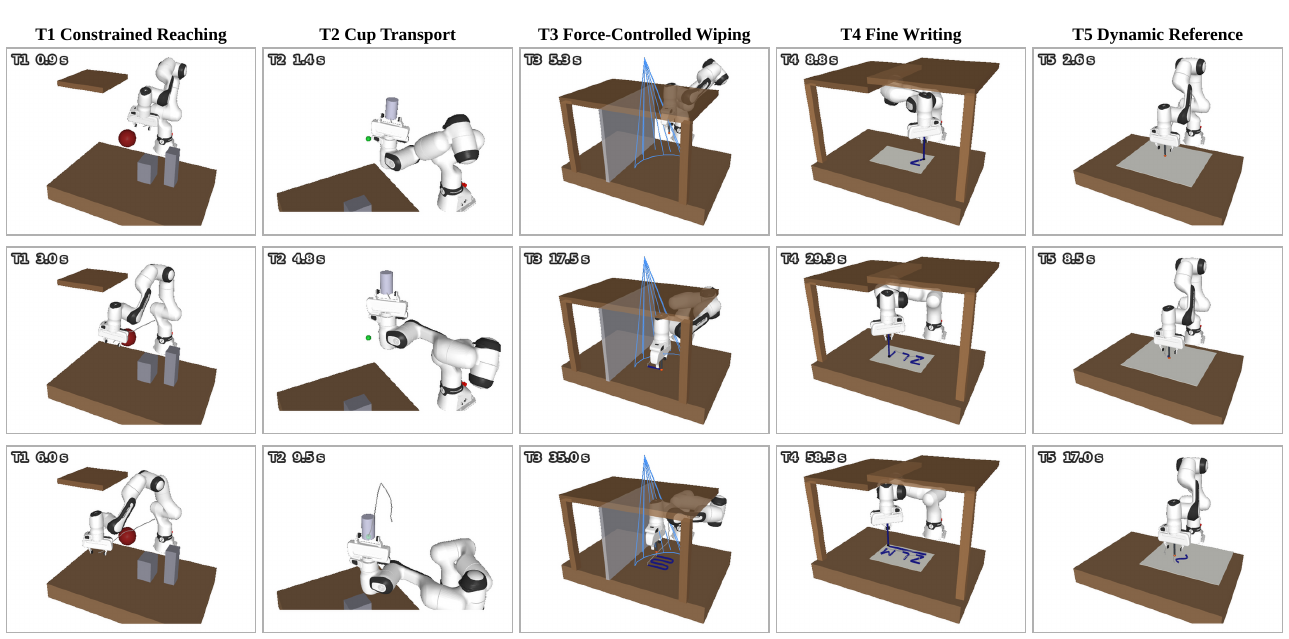}
  \caption{Representative simulation sequences of five complex open-ended tasks. From left to right: T1, constrained reaching; T2, cup transport; T3, constant-force wiping; T4, fine-grained writing; and T5, dynamic-reference tracking. Each column shows three consecutive moments during execution.}
  \label{fig:sim_tasks}
\end{figure}

The five categories of complex open-ended tasks involve fine-grained control over multiple robot parts, including combined control of multiple physical attributes across three types of controlled entities: the end effector, joints, and links. Fig.~\ref{fig:sim_tasks} shows representative simulation execution sequences for the five tasks, with each column displaying three consecutive moments of the same task to illustrate how the robot coordinates goals, constraints, and physical interaction conditions across stages based on the active specification set.

Table~\ref{tab:open_ended} compares the joint execution performance of different motion interfaces when motion representations are authored by human experts versus autonomously generated by VLMs, evaluated in controlled trials under identical random seeds.

\begin{table}[t]
  \centering
  \caption{Success rates of motion interfaces on five task categories (\%).}
  \label{tab:open_ended}
  \footnotesize
  \setlength{\tabcolsep}{5.5pt}
  \begin{tabular}{llccccccc}
    \toprule
    \textbf{Specification source} & \textbf{Motion interface} & \makecell{\textbf{T1}\\\textbf{Reaching}} & \makecell{\textbf{T2}\\\textbf{Transport}} & \makecell{\textbf{T3}\\\textbf{Wiping}} & \makecell{\textbf{T4}\\\textbf{Writing}} & \makecell{\textbf{T5 Dynamic}\\\textbf{reference}} & \textbf{JSR $\uparrow$} & \textbf{GSR $\uparrow$} \\
    \midrule
    \multirow{3}{*}{\textbf{Expert-written}}
      & \textbf{PMS} & \textbf{78.0} & 62.0 & \textbf{92.0} & \textbf{90.0} & \textbf{98.0} & \textbf{84.0} & \textbf{87.4} \\
      & CoRAL\textsuperscript{$\dagger$} & 32.0 & \textbf{72.0} & 0.0 & 71.0 & 95.0 & 54.0 & 63.0 \\
      & L2R\textsuperscript{$\dagger$} & 35.0 & 0.0 & 0.0 & 0.0 & 0.0 & 7.0 & 33.2 \\
    \midrule
    \multirow{4}{*}{\textbf{VLM-generated}}
      & \textbf{PMS} & 52.0 & \textbf{62.0} & \textbf{27.0} & \textbf{32.0} & \textbf{67.0} & \textbf{48.0} & \textbf{71.0} \\
      & CoRAL\textsuperscript{$\dagger$} & 37.0 & 33.0 & 0.0 & 2.0 & 7.0 & 15.8 & 28.0 \\
      & L2R\textsuperscript{$\dagger$} & \textbf{60.0} & 2.0 & 0.0 & 0.0 & 0.0 & 12.4 & 18.0 \\
      & FSM\textsuperscript{$\dagger$} & 18.0 & 8.0 & 0.0 & 0.0 & 0.0 & 5.2 & 16.8 \\
    \bottomrule
  \end{tabular}
\end{table}

Table~\ref{tab:open_ended} shows that \textbf{the PMS interface yields higher joint satisfaction rates in complex open-ended tasks involving multiple controlled entities and physical quantities, with particularly pronounced advantages in sustained-contact and fine-grained tool-point control.} With expert-written PMS, the overall JSR reaches 84.0\%, outperforming the strongest baseline (CoRAL\textsuperscript{$\dagger$}) by 30.0 percentage points. In T3 (constant-force wiping), PMS attains 92.0\% JSR versus 0.0\% for CoRAL\textsuperscript{$\dagger$}. The robot must continuously move the wiping tool while maintaining normal contact force, tool orientation, and clearance between its link and the shelf---constraints that simultaneously restrict the same joint trajectory. In T4 (fine-grained writing), it achieves 90.0\% JSR, compared with 71.0\% for CoRAL\textsuperscript{$\dagger$}. These two benchmarks show that PMS can organize requirements across different robot parts and kinematic or force attributes into independent specifications and coordinate their execution through the unified motion solver.

\textbf{When motion representations are autonomously generated by a pretrained VLM, PMS still supports the formulation and composition of complex motion requirements, achieving higher joint satisfaction rates.} VLM-generated PMS achieves an overall JSR of 48.0\%, compared with 15.8\% for CoRAL\textsuperscript{$\dagger$}, 12.4\% for L2R\textsuperscript{$\dagger$}, and 5.2\% for FSM\textsuperscript{$\dagger$}. In T4 (fine-grained writing), it reaches 32.0\% versus 2.0\% for CoRAL\textsuperscript{$\dagger$}; in T5 (dynamic-reference tracking), it reaches 67.0\% versus 7.0\%. T4 requires the model to jointly specify the pen-tip trajectory, tool orientation, writing speed, and joint-space clearance, whereas T5 demands continuously updating targets and reference bases as the paper moves. Results on both tasks show that PMS enables VLMs to organize diverse control objectives into jointly solvable specifications and execute complex constraint combinations without task-specific policy training.

VLM-generated PMS also attains a GSR of 71.0\%, exceeding its JSR of 48.0\%. This gap highlights the distinction between completing a nominal goal and jointly satisfying all motion requirements. Even when the robot completes nominal task goals such as writing or transport, constraints on orientation, speed, or spatial clearance may still remain unsatisfied in certain execution stages. Open-ended motion control therefore needs to be evaluated in terms of both goal completion and individual physical constraints. In the relatively simple tasks T1 and T2, some baselines achieve higher joint satisfaction rates under specific conditions; however, as combinations of controlled entities and physical attributes grow more complex, PMS exhibits increasingly clear advantages in expressing and executing control demands.

To further examine PMS's coverage of different types of motion requirements, representative items are selected along dimensions including controlled entities, reference bases, physical attributes, goal semantics, and temporal semantics, with their per-specification satisfaction rates reported in Table~\ref{tab:psr}. Table~\ref{tab:psr} also lists the number of randomized trials evaluating each category, reflecting its actual evaluation frequency.

\begin{table}[t]
  \centering
  \caption{Per-specification satisfaction rates for representative motion requirements (PSR, \%).}
  \label{tab:psr}
  \footnotesize
  \setlength{\tabcolsep}{2.6pt}
  \begin{tabular}{lcccccccc}
    \toprule
    \textbf{Primary dimension} & \textbf{C} & \textbf{C} & \textbf{R} & \textbf{P} & \textbf{P} & \textbf{G} & \textbf{G} & \textbf{T} \\
    \cmidrule(lr){2-9}
    \textbf{Motion requirement type} &
      \makecell{Clearance of\\a designated\\link} &
      \makecell{Tool-point\\control} &
      \makecell{Moving\\reference\\frame} &
      \makecell{Contact-force\\maintenance} &
      \makecell{Speed\\limits} &
      \makecell{Path\\trajectory} &
      \makecell{Spatial\\exclusion\\zone} &
      \makecell{Stage-dependent\\requirement\\adjustment} \\
    \midrule
    \textbf{Expert PMS} & 98.0 & 100.0 & 100.0 & 95.7 & 99.8 & 100.0 & 100.0 & 88.9 \\
    \textbf{VLM PMS}    & 76.0 & 73.0  & 67.0  & 78.0 & 97.5 & 62.5  & 72.0  & 78.8 \\
    Number of tests     & 300  & 100   & 100   & 300  & 400  & 200   & 100   & 99   \\
    \bottomrule
  \end{tabular}
  \tabnote{C, R, P, G, and T denote the primary dimensions involved in the listed motion requirements. A requirement may involve multiple dimensions. H (Hierarchy of Constraints) is evaluated separately in Fig.~\ref{fig:ablations}(b). ``Number of tests'' denotes how often each requirement type was evaluated across the 500 compound-task tests; a single test may involve multiple requirement types.}
\end{table}

Table~\ref{tab:psr} shows that PMS covers diverse types of motion requirements. With expert-written PMS, tool-point control, moving reference frames, path trajectories, and spatial exclusion zones all reach 100.0\% satisfaction. Speed limits attain 99.8\%, while designated-link clearance, contact-force maintenance, and stage-dependent requirement adjustment reach 98.0\%, 95.7\%, and 88.9\%, respectively. These outcomes confirm that specifications involving different controlled entities, reference bases, and physical attributes can be expressed within the same structure and incorporated into a unified motion solving process.

When PMS is generated by a VLM, all types of control targets are satisfied to varying degrees: speed limits reach 97.5\% PSR, whereas complex geometric motion, dynamic references, and contact constraints achieve relatively lower satisfaction rates. These constraints require the model to further determine controlled entities, reference bases, and goal conditions. Together with Table~\ref{tab:open_ended}, these findings indicate that formulating and combining such requirements remain key factors affecting joint execution. PMS's structured representation enables the execution status of different specification types to be evaluated independently, providing a basis for subsequent motion feedback and per-specification adjustment.

\subsection{Cross-Task Execution on Public Manipulation Benchmarks}
\label{sec:exp-libero}

To further evaluate SpecMotion's cross-task adaptability, we select five tasks each from LIBERO and LIBERO-PRO, covering object pick-and-place, inter-object spatial relations, and variations in object positions and task conditions. All methods query the claude-haiku-5-5 API in a zero-shot setting across 50 trials per task, with results reported in Table~\ref{tab:libero}.

\begin{table}[t]
  \centering
  \caption{Task success rates on ten LIBERO and LIBERO-PRO manipulation tasks (\%).}
  \label{tab:libero}
  \footnotesize
  \setlength{\tabcolsep}{5.2pt}
  \begin{tabular}{lcccccccccccc}
    \toprule
    \multirow{2}{*}{\textbf{Motion interface}} & \multicolumn{6}{c}{\textbf{LIBERO}} & \multicolumn{6}{c}{\textbf{LIBERO-PRO}} \\
    \cmidrule(lr){2-7} \cmidrule(lr){8-13}
      & \textbf{L1} & \textbf{L2} & \textbf{L3} & \textbf{L4} & \textbf{L5} & \textbf{Mean} & \textbf{P1} & \textbf{P2} & \textbf{P3} & \textbf{P4} & \textbf{P5} & \textbf{Mean} \\
    \midrule
    \textbf{PMS} & 94 & \textbf{100} & \textbf{100} & \textbf{96} & \textbf{100} & \textbf{98.0} & \textbf{70} & \textbf{90} & \textbf{98} & \textbf{98} & 94 & \textbf{90.0} \\
    FSM\textsuperscript{$\dagger$} & \textbf{96} & \textbf{100} & 96 & 36 & 24 & 70.4 & 16 & 12 & 18 & 84 & \textbf{98} & 45.6 \\
    CoRAL\textsuperscript{$\dagger$} & 18 & 48 & 34 & 54 & 52 & 41.2 & 36 & 38 & 56 & 24 & 68 & 44.4 \\
    L2R\textsuperscript{$\dagger$} & 4 & 0 & 0 & 62 & \textbf{100} & 33.2 & 0 & 0 & \textbf{98} & 0 & 0 & 19.6 \\
    \bottomrule
  \end{tabular}
  \tabnote{LIBERO: L1, place cheese in the bowl; L2, place salad dressing in the basket; L3, place orange juice in the basket; L4, black bowl between the plate and the small bowl; L5, place the black bowl on the small bowl into the plate. LIBERO-PRO: P1, black bowl beside the cookie box; P2, black bowl on the stove; P3, black bowl on the small bowl (position perturbation); P4, place the bowl on top of the cabinet (position perturbation); P5, place the wine bottle in the bowl (task perturbation). Each task is tested 50 times. ``Mean'' is the overall success rate across the five tasks in the corresponding benchmark. Bold indicates the highest success rate for each task or benchmark, including ties.}
\end{table}

Table~\ref{tab:libero} shows that PMS's overall success rates on the selected LIBERO and LIBERO-PRO tasks reach 98.0\% and 90.0\%, respectively, outperforming the strongest baseline (FSM\textsuperscript{$\dagger$}) by 27.6\% and 44.4\%, respectively. L2R\textsuperscript{$\dagger$} can only specify target positions and struggles to express motion constraints during obstacle avoidance, yielding a 0\% success rate on tasks involving obstacles. Under multi-object spatial relations and perturbed scenes, the pretrained VLM specifies controlled entities, reference bases, and manipulation goals through PMS, and the same unified solver generates the corresponding actions. These results confirm that SpecMotion enables autonomous formulation and execution of motion requirements across diverse tasks without policy training or VLM fine-tuning, demonstrating strong adaptability in open-ended settings.

\subsection{Ablation Studies}
\label{sec:exp-ablation}

\begin{figure}[t]
  \centering
  \includegraphics[width=\linewidth]{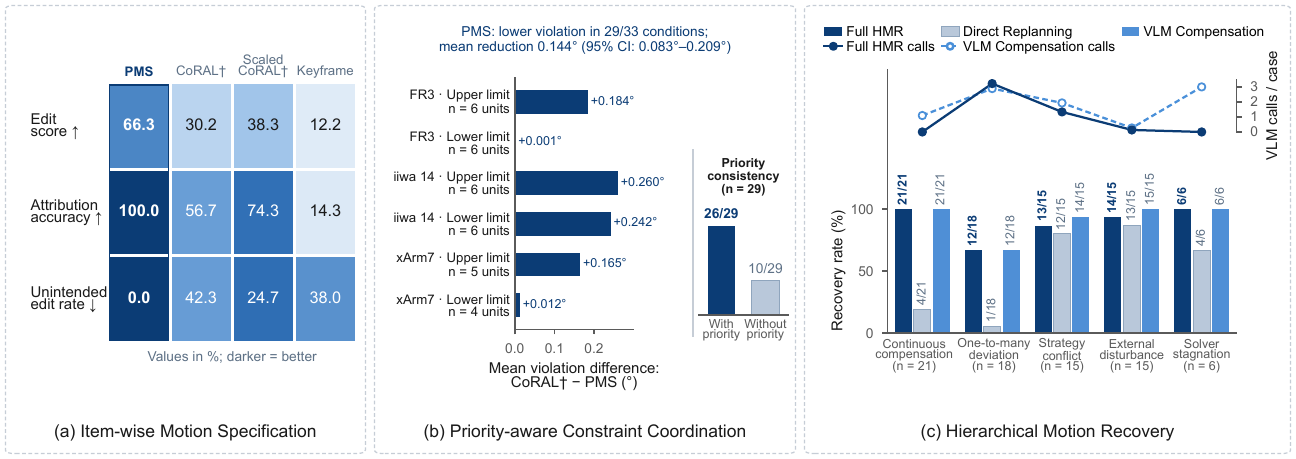}
  \caption{Ablation studies of the key designs. (a)~Feedback-driven editing across four motion representations, comprising 150 fault scenarios in which two VLMs independently edit the four representations, yielding 1,200 responses. (b)~Constraint hierarchy and tiered evaluation: the left panel shows the mean difference in maximum tilt-limit exceedance between CoRAL\textsuperscript{$\dagger$} and PMS, computed with equal weighting after grouping by robot, task, and bound direction; the right panel shows requirement satisfaction with and without priorities retained. (c)~Recovery rates and numbers of VLM calls across five fault categories, with overall results reported in Table~\ref{tab:hmr_overhead}.}
  \fignote{The fault scenarios in (a) are constructed from six press-and-slide tasks on FR3, iiwa 14, and xArm7, involving deviations in force, speed, tilt, elbow position, and combinations thereof. In (b), the left-panel difference is defined as $\text{CoRAL}^\dagger - \text{PMS}$, where positive values indicate smaller limit exceedances with PMS.}
  \label{fig:ablations}
\end{figure}

To examine the contributions of PMS, the unified motion solver, and HMR, we investigate three questions: whether a VLM can use PMS to express, track, and modify control specifications item by item; whether the unified motion solver can coordinate conflicting motion requirements according to VLM-specified constraint hierarchies; and how per-specification feedback, cross-round history, and tiered refinement in HMR affect fault recovery performance and processing overhead. We conduct four sets of experiments: Figs.~\ref{fig:ablations}(a) and~\ref{fig:ablations}(b) evaluate representation editability and priority-aware coordination, Table~\ref{tab:feedback} isolates error reporting, and Fig.~\ref{fig:ablations}(c) with Table~\ref{tab:hmr_overhead} compare repair performance and latency across identical fault trials.

Fig.~\ref{fig:ablations}(a) examines whether a VLM can autonomously identify and repair unsatisfied specifications from SpecMotion's execution logs. gemini-3.8-flash (Flash) and gemini-4-argon (Argon) each receive identical task descriptions and logs under four representations: PMS, CoRAL\textsuperscript{$\dagger$}, Scaled CoRAL\textsuperscript{$\dagger$}, and keyframe waypoints. Each model independently decides which fields to modify. We use three metrics---editing score, attribution accuracy, and unintended edit rate---to evaluate the expected satisfaction of all requirements after editing, whether unsatisfied items are correctly identified, and erroneous modifications to unrelated entries, respectively. Results show that PMS achieves 100\% attribution accuracy with no unintended edits and an average editing score of 66.3\%, outperforming CoRAL\textsuperscript{$\dagger$} (30.2\%), Scaled CoRAL\textsuperscript{$\dagger$} (38.3\%), and the keyframe representation (12.2\%). In PMS, each entry explicitly binds its target, tolerance, and tunable parameters, allowing the model to directly pinpoint out-of-tolerance variables from actual execution values and restrict edits to the offending entries. By contrast, CoRAL\textsuperscript{$\dagger$} variants organize motion goals as weighted terms in which targets and execution constraints are distributed across multiple parameters, making misattribution or collateral edits more likely.

Fig.~\ref{fig:ablations}(b) tests whether the unified motion solver can coordinate multiple conflicting motion requirements according to the constraint hierarchy specified by the VLM. In the left experiment, upper- or lower-bound tool-tilt limits are added to existing specification sets across six tasks on FR3, iiwa 14, and xArm7, yielding 33 valid test units evaluated with three random seeds each. With identical inputs and solver settings, we compare hierarchical aggregation (PMS) against flat weighted aggregation (CoRAL\textsuperscript{$\dagger$}) by measuring the maximum tilt exceedance during contact. Across 33 valid test conditions, compared with CoRAL\textsuperscript{$\dagger$}'s single-level weighted evaluation, PMS's tiered evaluation achieves smaller tilt-limit violations in 29 conditions, reducing the maximum tilt exceedance by $0.144^\circ$ on average (95\% confidence interval [CI]: $0.083^\circ\text{--}0.209^\circ$). The right experiment further constructs cases where primary task goals and secondary joint-configuration preferences cannot be satisfied simultaneously. Among 29 shared valid conditions, 26 preserve the intended priority order when priorities are retained, versus only 10 when priorities are removed. Under CoRAL\textsuperscript{$\dagger$}'s single-level weighted evaluation, tilt limits participate in candidate scoring alongside other motion objectives, so improvements elsewhere can offset penalties from tilt violations. These results show that by evaluating motion specifications item by item and aggregating candidate scores according to PMS's constraint hierarchy, the unified motion solver amplifies the influence of critical constraints on motion selection and prioritizes primary task goals when constraints conflict.

To evaluate how different forms of execution feedback affect motion refinement, we compare VLM performance under identical fault instances and adjustment workflows. Our Report feedback provides the target value, actual measured value, and residual for each specification while retaining prior adjustment records and outcomes across consecutive rounds. Three baselines are evaluated: Outcome indicates only success or failure, RawLog-Eq provides an equal amount of raw quantitative logs, and NoTrend removes cross-round history. Table~\ref{tab:feedback} shows that Report achieves a 64.9\% first-round success rate, markedly higher than Outcome (6.0\%) and close to RawLog-Eq (63.3\%). For instances where both Report and NoTrend fail in the first round, retaining cross-round history increases the three-round success rate from 61.9\% to 87.2\%, with gains mainly observed in Flash and Argon. Experimental results show that quantitative deviation information and cross-round history help VLMs determine adjustment directions for motion requirements and improve multi-round success rates. SpecMotion continuously acquires per-specification residuals and their histories via item-wise evaluation, feeding directly into rule-based compensation and VLM reconstruction.

\begin{table}[t]
  \centering
  \caption{Ablation results for per-specification execution feedback and cross-round residual history.}
  \label{tab:feedback}
  \footnotesize
  \setlength{\tabcolsep}{5.5pt}
  \begin{tabular}{llccc}
    \toprule
    \textbf{Evaluated factor} & \textbf{Feedback condition} & \makecell{\textbf{Instances /}\\\textbf{trials}} & \makecell{\textbf{Refinement}\\\textbf{success rate (\%)}} & \makecell{\textbf{Mean refinement}\\\textbf{rounds}} \\
    \midrule
    \multirow{2}{*}{\makecell[l]{Quantitative deviation\\information}}
      & \textbf{Report} (full per-specification feedback) & 150 / 450 & First round: \textbf{64.9} & \textbf{1.48} \\
      & Outcome (success/failure only)                    & 150 / 450 & First round: 6.0          & 3.81 \\
    \midrule
    \multirow{2}{*}{Feedback organization}
      & \textbf{Report} (full per-specification feedback) & 150 / 450 & First round: \textbf{64.9} & \textbf{1.48} \\
      & RawLog-Eq (equal-length raw records)              & 150 / 450 & First round: 63.3         & 1.54 \\
    \midrule
    \multirow{2}{*}{\makecell[l]{Cross-round residual\\history}}
      & \textbf{Report} (full per-specification feedback) & 56 / 156  & Within 3 rounds: \textbf{87.2} & \textbf{2.34} \\
      & NoTrend (history removed)                         & 56 / 156  & Within 3 rounds: 61.9          & 2.93 \\
    \bottomrule
  \end{tabular}
  \tabnote{Report provides per-specification execution feedback, including target values, actual execution values, and residuals, and retains adjustment histories across refinement rounds. First-round refinement success rate is the fraction of cases meeting the criteria after the first refinement; success within three rounds is the fraction meeting the criteria within at most three rounds. The mean number of refinement rounds is the number required to first satisfy the criteria, with cases that remain unsuccessful after three rounds counted as four. The complete test includes 150 fault instances and three VLMs, yielding 450 model-instance trial pairs. The comparison with NoTrend analyzes only the 156 trial pairs in which both conditions failed in the first round, covering 56 distinct fault instances. Report is a feedback configuration and represents a different comparison dimension from the full HMR refinement strategy in Table~\ref{tab:hmr_overhead}.}
\end{table}

Fig.~\ref{fig:ablations}(c) and Table~\ref{tab:hmr_overhead} further evaluate HMR's fault-recovery capability and computational overhead across five fault categories: persistent compensation bias (labeled Continuous compensation in Fig.~\ref{fig:ablations}(c)), one-to-many deviations (coupled multi-constraint errors), conflicts between motion requirements, external disturbances, and solver stagnation. We compare five strategies, including full HMR, direct replanning, and VLM-based local adjustments. Fig.~\ref{fig:ablations}(c) shows that for persistent compensation bias faults, full HMR recovers all 21 trials whereas direct replanning recovers only four; for requirement conflict faults, both perform comparably. Steady-state drift can be eliminated by tuning execution-level offsets, whereas structural incompatibilities require rebuilding the specifications and their timing. Using per-specification residuals and optimizer states, our tiered strategy resolves local deviations through rule-based offsets or low-level remedies first, invoking VLM reconstruction only when these measures stop improving execution. Overall, full HMR achieves an 88.0\% fault recovery rate, outperforming direct replanning and replanning + diagnosis by 42.7 and 40.0 percentage points, respectively. Compared with VLM local compensation, full HMR reduces VLM calls by 36.3\% and total fault-handling time by 37.2\% while lowering recovery rate by only 2.7 percentage points. Compared with Without diagnosis, full HMR reduces total fault-handling time by 24.7\%. These results demonstrate that HMR selects appropriate refinement strategies based on per-specification execution residuals and solver states, promptly correcting local motion deviations while maintaining high recovery rates and reducing refinement overhead.

\begin{table}[t]
  \centering
  \caption{Overall recovery performance and computational overhead of refinement strategies.}
  \label{tab:hmr_overhead}
  \footnotesize
  \setlength{\tabcolsep}{5pt}
  \begin{tabular}{lcccccc}
    \toprule
    \textbf{Refinement strategy} & \makecell{\textbf{Recovered}\\\textbf{trials}} & \makecell{\textbf{Recovery}\\\textbf{rate (\%) $\uparrow$}} & \makecell{\textbf{VLM calls}\\\textbf{/ case $\downarrow$}} & \makecell{\textbf{Tokens}\\\textbf{/ case $\downarrow$}} & \makecell{\textbf{VLM wait}\\\textbf{(s / case) $\downarrow$}} & \makecell{\textbf{Total time}\\\textbf{(s / case) $\downarrow$}} \\
    \midrule
    \textbf{Full HMR}      & 66 / 75          & 88.0          & \textbf{1.07} & 6,693          & \textbf{38.7} & \textbf{75.7} \\
    Direct replanning      & 34 / 75          & 45.3          & 1.19          & 10,749         & 55.6          & 91.1 \\
    Replanning + diagnosis & 36 / 75          & 48.0          & 1.12          & 9,944          & 59.1          & 90.5 \\
    VLM local compensation & \textbf{68 / 75} & \textbf{90.7} & 1.68          & 8,578          & 69.0          & 120.5 \\
    Without diagnosis      & 65 / 75          & 86.7          & 1.09          & \textbf{6,338} & 59.8          & 100.5 \\
    \bottomrule
  \end{tabular}
  \tabnote{A total of 25 independent fault configurations are repeated three times each, yielding 75 trials per strategy and 375 trials across the five strategies. Fig.~\ref{fig:ablations}(c) presents the results of three strategies by fault category; this table summarizes overall recovery and mean overhead for all five strategies. The refinement experiments use deepseek-v4.1-flash.}
\end{table}

\subsection{Real-Robot Validation}
\label{sec:exp-real}

\begin{figure}[t]
  \centering
  \includegraphics[width=\linewidth]{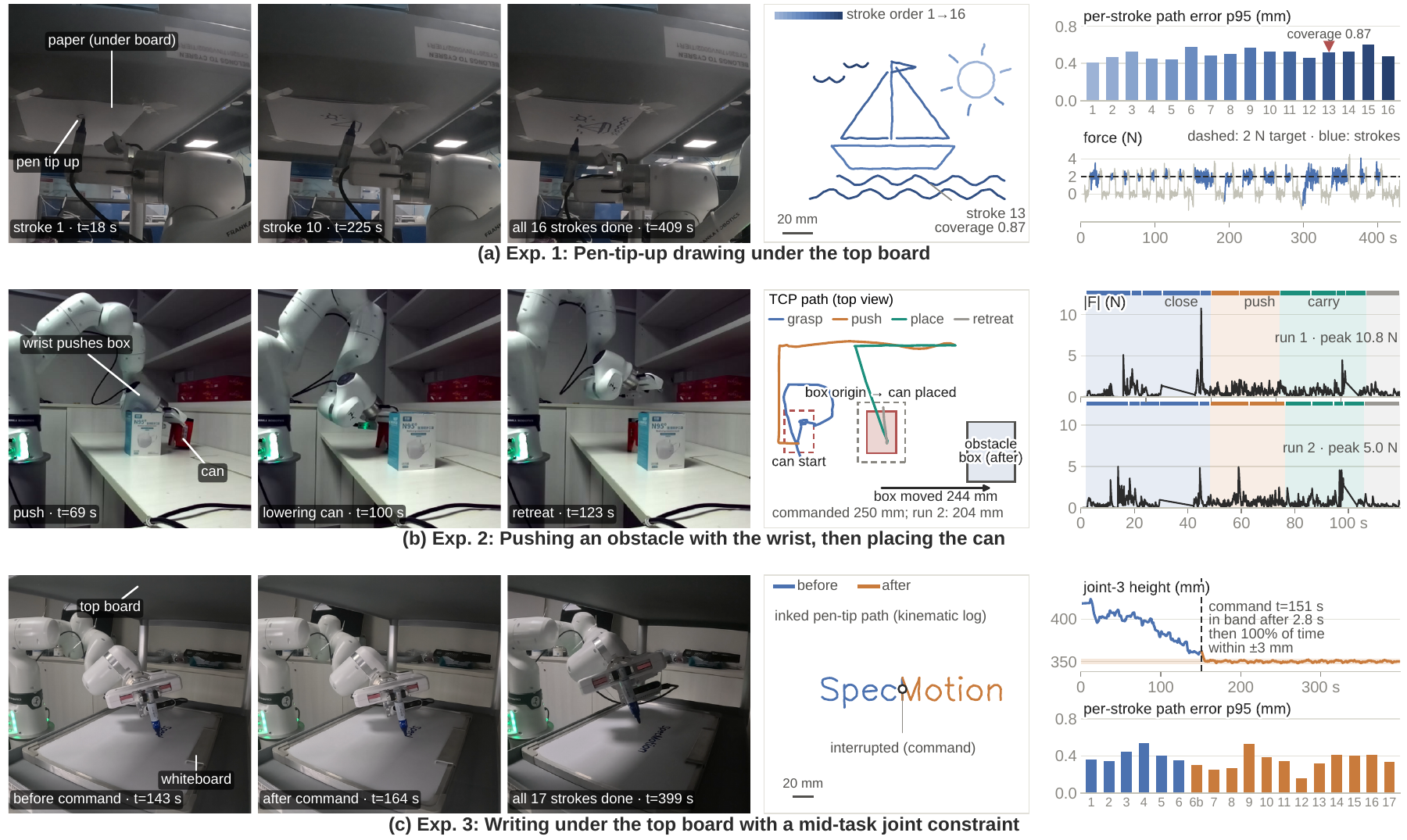}
  \caption{Compound motion experiments on the real Franka FR3 robot. (a)~Execution images, pen-tip trajectory, and contact-force records for inverted drawing in a confined workspace. (b)~Sideways grasping, wrist-based object pushing, and placement, together with motion and force records. (c)~Motion sequences and execution records before and after the introduction of a joint-height requirement while writing the method name.}
  \label{fig:real_robot}
\end{figure}

To validate SpecMotion in physical environments, we conduct three experiments on a Franka FR3 arm examining coordinated multi-attribute control in a confined workspace, multi-part coordination across task stages, and online responsiveness to newly added motion requirements during execution. Fig.~\ref{fig:real_robot} and Table~\ref{tab:real_robot} present the execution sequences and quantitative records.

\paragraph{Inverted drawing in a confined workspace.}
As shown in Fig.~\ref{fig:real_robot}(a), the robot keeps the pen tip pointing upward inside a narrow compartment to draw a 16-stroke sailboat on paper beneath an overhead panel, simultaneously regulating pen-tip path, tool orientation, and contact force under restricted kinematic configurations. All 16 strokes are completed, of which 15 satisfy both stroke-coverage and path-accuracy criteria, with stroke 13 achieving 87\% coverage, slightly below the prescribed threshold. The 95th-percentile (p95) trajectory error for every stroke does not exceed 0.60~mm, pen-axis tilt remains within the prescribed range, and contact force varies around the target value, demonstrating the system's ability to coordinate combined requirements across different physical quantities.

\paragraph{Wrist pushing and placement.}
As shown in Fig.~\ref{fig:real_robot}(b), the robot side-grasps a can, pushes an obstacle box aside with its forearm wrist, and places the can at the box's original location. This task switches controlled entities (gripper, link, and end effector) and active specifications across action stages. Both runs complete the prescribed operations, with object placement errors of 3~mm and 7~mm and held-object tilt satisfying the constraint in both runs. Carton displacement acts as a soft constraint with a 250~mm target, yielding measured displacements of 244~mm and 204~mm. These trials show that SpecMotion can organize motion requirements across different robot parts by task stage and execute them coherently during multi-stage physical interaction.

\paragraph{Introducing a new constraint during execution.}
As shown in Fig.~\ref{fig:real_robot}(c), during the sixth stroke of writing the method name (``SpecMotion''), the robot receives an additional command to hold joint 3 at a height of 350~mm above the table. SpecMotion updates the active specification set online and reconfigures the arm while preserving the original writing requirements. The height of the joint 3 reference point enters the target range within 2.8~s and subsequently remains within the $\pm 3$~mm tolerance band for 100\% of the execution time. The robot ultimately completes all 17 strokes. This confirms that our framework can incorporate a new local constraint mid-motion without interrupting the primary task.

\begin{table}[t]
  \centering
  \caption{Targets and measured outcomes of complex open-ended tasks on the real FR3 robot.}
  \label{tab:real_robot}
  \footnotesize
  \setlength{\tabcolsep}{6pt}
  \begin{tabularx}{\linewidth}{>{\raggedright\arraybackslash}p{3.5cm} >{\raggedright\arraybackslash}p{3.5cm} >{\raggedright\arraybackslash}X >{\raggedright\arraybackslash}X}
    \toprule
    \textbf{Experiment} & \textbf{Motion requirement} & \textbf{Target or evaluation criterion} & \textbf{Measured result} \\
    \midrule
    \multirow{4}{3.5cm}{\textbf{Inverted drawing in a confined workspace}}
      & Joint stroke satisfaction & Trajectory error p95 $\le 4$~mm; coverage $\ge 90\%$ & 15/16 strokes satisfied \\\addlinespace[2pt]
      & Pen-tip trajectory error  & p95 $\le 4$~mm & 0.41--0.60~mm \\\addlinespace[2pt]
      & Maximum pen-axis tilt     & $\le 10^\circ$ & $8.3^\circ$ \\\addlinespace[2pt]
      & Normal contact force      & Target: 2~N & Mean: 1.62--2.28~N \\
    \midrule
    \multirow{3}{3.5cm}{\textbf{Wrist pushing and placement}}
      & Carton displacement       & 250~mm & 244 / 204~mm \\\addlinespace[2pt]
      & Object placement error    & $\le 20$~mm & 3 / 7~mm \\\addlinespace[2pt]
      & Held-object tilt          & $\le 4^\circ$ & $4.0^\circ$ / $3.9^\circ$ \\
    \midrule
    \multirow{4}{3.5cm}{\textbf{New requirement during execution}}
      & Joint 3 height            & $350 \pm 3$~mm & Entered target range within 2.8~s \\\addlinespace[2pt]
      & New-constraint maintenance & After entering target band; target band $\pm 3$~mm & 100\% \\\addlinespace[2pt]
      & Joint 3 height error      & After entering target band & $\le 3.00$~mm (100\% within $\pm 3$~mm band) \\\addlinespace[2pt]
      & Writing task completion   & Complete all strokes & 17/17 strokes completed \\
    \bottomrule
  \end{tabularx}
  \tabnote{In the wrist pushing and placement experiment, values separated by ``/'' correspond to the first and second independent runs, respectively. The values 15/16 and 17/17 denote the numbers of strokes satisfying the criteria or completed, respectively, relative to the total number of strokes. p95 denotes the 95th-percentile error. Height error and constraint maintenance rate in the third experiment are computed from execution records after the joint 3 height enters the target band.}
\end{table}

These experiments demonstrate that SpecMotion can coordinate combined motion requirements across different controlled entities and physical attributes in real physical environments, and respond to newly added constraints through online specification adjustment.

\section{Discussion and Future Work}
\label{sec:discussion}

SpecMotion uses parameterized motion specifications with explicit physical meanings as its basic primitives. By unifying controlled entities, kinematic and force attributes, and temporal rules, PMS lets VLMs flexibly compose and edit individual specifications for open-ended demands. Based on this motion representation, higher-level motion skills such as real-time tracking can be further constructed, reducing repeated planning and VLM calls. Meanwhile, the editability and explicit constraint representation of motion specifications support reliable and safe foundation-model-driven robot control. By running receding-horizon optimization at 50~Hz, SpecMotion enables foundation models to exert fine-grained control over multiple physical attributes across arbitrary robot parts, showing strong promise for high-reliability industrial applications.

Currently, the system remains constrained by VLM specification generation capability, environmental perception speed, and physical-attribute prediction accuracy, resulting in limited adaptability to fast dynamic scenes. Future work will explore specialized VLM training for PMS authoring, composition, editing, and feedback interpretation to strengthen physical motion reasoning and control. In parallel, we aim to improve perception speed and precision while extending the horizon and fidelity of motion prediction for complex open-ended tasks and dynamic scenes.

\bibliographystyle{unsrtnat}
\bibliography{references}

\begin{thebibliography}{50}
\providecommand{\natexlab}[1]{#1}
\providecommand{\url}[1]{\texttt{#1}}
\expandafter\ifx\csname urlstyle\endcsname\relax
  \providecommand{\doi}[1]{doi: #1}\else
  \providecommand{\doi}{doi: \begingroup \urlstyle{rm}\Url}\fi

\bibitem[Luo et~al.(2025)Luo, Xu, Wu, and Levine]{luo2025precise}
J.~Luo, C.~Xu, J.~Wu, and S.~Levine.
\newblock Precise and dexterous robotic manipulation via human-in-the-loop
  reinforcement learning.
\newblock \emph{Science Robotics}, 10\penalty0 (105):\penalty0 eads5033, 2025.
\newblock \doi{10.1126/scirobotics.ads5033}.

\bibitem[Chen et~al.(2025)Chen, Tian, Liu, et~al.]{chen2025conrft}
Y.~Chen, S.~Tian, S.~Liu, et~al.
\newblock {ConRFT}: A reinforced fine-tuning method for {VLA} models via
  consistency policy.
\newblock In \emph{Proceedings of Robotics: Science and Systems (RSS)}, 2025.

\bibitem[Jiang et~al.(2025)Jiang, Fang, Roy, et~al.]{jiang2025streaming}
S.~Jiang, X.~Fang, N.~Roy, et~al.
\newblock Streaming flow policy: Simplifying diffusion/flow-matching policies
  by treating action trajectories as flow trajectories.
\newblock In \emph{Proceedings of the 9th Conference on Robot Learning (CoRL)},
  volume 305, pages 238--257. PMLR, 2025.

\bibitem[Zitkovich et~al.(2023)Zitkovich, Yu, Xu, et~al.]{zitkovich2023rt2}
B.~Zitkovich, T.~Yu, S.~Xu, et~al.
\newblock {RT-2}: Vision-language-action models transfer web knowledge to
  robotic control.
\newblock In \emph{Proceedings of the 7th Conference on Robot Learning (CoRL)},
  volume 229, pages 2165--2183. PMLR, 2023.

\bibitem[Kim et~al.(2025{\natexlab{a}})Kim, Pertsch, Karamcheti,
  et~al.]{kim2025openvla}
M.~J. Kim, K.~Pertsch, S.~Karamcheti, et~al.
\newblock {OpenVLA}: An open-source vision-language-action model.
\newblock In \emph{Proceedings of the 8th Conference on Robot Learning (CoRL)},
  volume 270, pages 2679--2713. PMLR, 2025{\natexlab{a}}.

\bibitem[Wu et~al.(2025)Wu, Hou, Liu, et~al.]{wu2025robomind}
K.~Wu, C.~Hou, J.~Liu, et~al.
\newblock {RoboMIND}: Benchmark on multi-embodiment intelligence normative data
  for robot manipulation.
\newblock In \emph{Proceedings of Robotics: Science and Systems (RSS)}, 2025.

\bibitem[Mu et~al.(2025)Mu, Chen, Chen, et~al.]{mu2025robotwin}
Y.~Mu, T.~Chen, Z.~Chen, et~al.
\newblock {RoboTwin}: Dual-arm robot benchmark with generative digital twins.
\newblock In \emph{Proceedings of the IEEE/CVF Conference on Computer Vision
  and Pattern Recognition (CVPR)}, pages 27649--27660, 2025.

\bibitem[Black et~al.(2025)Black, Brown, Darpinian, et~al.]{black2025pi05}
K.~Black, N.~Brown, J.~Darpinian, et~al.
\newblock $\pi_{0.5}$: {A} vision-language-action model with open-world
  generalization.
\newblock In \emph{Proceedings of the 9th Conference on Robot Learning (CoRL)},
  volume 305, pages 17--40. PMLR, 2025.

\bibitem[Iovino et~al.(2025)Iovino, F{\"o}rster, Falco,
  et~al.]{iovino2025btfsm}
M.~Iovino, J.~F{\"o}rster, P.~Falco, et~al.
\newblock Comparison between behavior trees and finite state machines.
\newblock \emph{IEEE Transactions on Automation Science and Engineering},
  22:\penalty0 21098--21117, 2025.
\newblock \doi{10.1109/TASE.2025.3610090}.

\bibitem[Zhang et~al.(2025)Zhang, Li, Qi, et~al.]{zhang2025codebt}
S.~Zhang, B.~Li, J.~Qi, et~al.
\newblock {Code-BT}: A code-driven approach to behavior tree generation for
  robot tasks planning with large language models.
\newblock In \emph{Proceedings of the International Joint Conference on
  Artificial Intelligence (IJCAI)}, pages 8814--8822, 2025.

\bibitem[Ao et~al.(2025)Ao, Wu, Wu, et~al.]{ao2025llmbt}
J.~Ao, F.~Wu, Y.~Wu, et~al.
\newblock {LLM-as-BT-Planner}: Leveraging {LLMs} for behavior tree generation
  in robot task planning.
\newblock In \emph{Proceedings of the IEEE International Conference on Robotics
  and Automation (ICRA)}, pages 1233--1239, 2025.
\newblock \doi{10.1109/ICRA55743.2025.11128454}.

\bibitem[Shen et~al.(2025)Shen, Garrett, Kumar, et~al.]{shen2025cutamp}
W.~Shen, C.~R. Garrett, N.~Kumar, et~al.
\newblock Differentiable {GPU}-parallelized task and motion planning.
\newblock In \emph{Proceedings of Robotics: Science and Systems (RSS)}, 2025.

\bibitem[Munn et~al.(2026)Munn, Tidd, B{\"o}hm, et~al.]{munn2026scalable}
H.~Munn, B.~Tidd, P.~B{\"o}hm, et~al.
\newblock Scalable multi-objective robot reinforcement learning through
  gradient conflict resolution.
\newblock In \emph{Proceedings of the IEEE International Conference on Robotics
  and Automation (ICRA)}, 2026.
\newblock \doi{10.1109/ICRA57385.2026.11695973}.

\bibitem[Jia et~al.(2026)Jia, Li, Chen, et~al.]{jia2026actionflow}
J.~Jia, G.~Li, X.~Chen, et~al.
\newblock Action-to-action flow matching.
\newblock In \emph{Proceedings of Robotics: Science and Systems (RSS)}, 2026.

\bibitem[Ghosh et~al.(2024)Ghosh, Walke, Pertsch, et~al.]{ghosh2024octo}
D.~Ghosh, H.~R. Walke, K.~Pertsch, et~al.
\newblock {Octo}: An open-source generalist robot policy.
\newblock In \emph{Proceedings of Robotics: Science and Systems (RSS)}, 2024.
\newblock \doi{10.15607/RSS.2024.XX.090}.

\bibitem[Chen et~al.(2026{\natexlab{a}})Chen, Chen, Chen,
  et~al.]{chen2026robotwin2}
T.~Chen, Z.~Chen, B.~Chen, et~al.
\newblock {RoboTwin 2.0}: A scalable data generator and benchmark with strong
  domain randomization for robust bimanual robotic manipulation.
\newblock In \emph{Proceedings of the 43rd International Conference on Machine
  Learning (ICML)}, volume 306, pages 13673--13699. PMLR, 2026{\natexlab{a}}.

\bibitem[Kim et~al.(2026)Kim, Gao, Lin, et~al.]{kim2026cosmos}
M.~J. Kim, Y.~Gao, T.~Y. Lin, et~al.
\newblock {Cosmos Policy}: Fine-tuning video models for visuomotor control and
  planning.
\newblock In \emph{Proceedings of the International Conference on Learning
  Representations (ICLR)}, 2026.

\bibitem[Ye et~al.(2026)Ye, Ge, Zheng, et~al.]{ye2026dreamzero}
S.~Ye, Y.~Ge, K.~Zheng, et~al.
\newblock World action models are zero-shot policies.
\newblock \emph{arXiv preprint arXiv:2602.15922}, 2026.

\bibitem[Yu et~al.(2026)Yu, Yuan, Zhang, et~al.]{yu2026openwam}
H.~Yu, D.~D. Yuan, J.~Zhang, et~al.
\newblock {OpenWAM}: An open framework for composable world-action models.
\newblock \emph{arXiv preprint arXiv:2610.07922}, 2026.

\bibitem[Chen et~al.(2026{\natexlab{b}})Chen, Bhatia, Glossop,
  et~al.]{chen2026steerable}
W.~Chen, J.~S. Bhatia, C.~Glossop, et~al.
\newblock Steerable vision-language-action policies for embodied reasoning and
  hierarchical control.
\newblock In \emph{Proceedings of Robotics: Science and Systems (RSS)},
  2026{\natexlab{b}}.
\newblock \doi{10.15607/RSS.2026.XXII.074}.

\bibitem[Chen et~al.(2026{\natexlab{c}})Chen, Tian, Wang,
  et~al.]{chen2026resteer}
Z.~Chen, A.~Tian, L.~Wang, et~al.
\newblock {ReSteer}: Quantifying and refining the steerability of multitask
  robot policies.
\newblock In \emph{Proceedings of Robotics: Science and Systems (RSS)},
  2026{\natexlab{c}}.
\newblock \doi{10.15607/RSS.2026.XXII.143}.

\bibitem[Huh et~al.(2026)Huh, Gu, Truong, et~al.]{huh2026homebody}
G.~Huh, C.~Gu, T.~E. Truong, et~al.
\newblock {HomeBody}: A humanoid that explores, remembers, and acts on its own.
\newblock Project page, \url{https://tml.stanford.edu/homebody/}, 2026.
\newblock Accessed November 13, 2026.

\bibitem[Tie et~al.(2025)Tie, Sun, Zhu, et~al.]{tie2025manual2skill}
C.~Tie, S.~Sun, J.~Zhu, et~al.
\newblock {Manual2Skill}: Learning to read manuals and acquire robotic skills
  for furniture assembly using vision-language models.
\newblock In \emph{Proceedings of Robotics: Science and Systems (RSS)}, 2025.

\bibitem[Fang et~al.(2024)Fang, Liu, Abbeel, et~al.]{fang2024moka}
K.~Fang, F.~Liu, P.~Abbeel, et~al.
\newblock {MOKA}: Open-world robotic manipulation through mark-based visual
  prompting.
\newblock In \emph{Proceedings of Robotics: Science and Systems (RSS)}, 2024.
\newblock \doi{10.15607/RSS.2024.XX.062}.

\bibitem[Yuan et~al.(2025)Yuan, Duan, Blukis, et~al.]{yuan2025robopoint}
W.~Yuan, J.~Duan, V.~Blukis, et~al.
\newblock {RoboPoint}: A vision-language model for spatial affordance
  prediction in robotics.
\newblock In \emph{Proceedings of the 8th Conference on Robot Learning (CoRL)},
  volume 270, pages 4005--4020. PMLR, 2025.

\bibitem[Huang et~al.(2023)Huang, Wang, Zhang, et~al.]{huang2023voxposer}
W.~Huang, C.~Wang, R.~Zhang, et~al.
\newblock {VoxPoser}: Composable {3D} value maps for robotic manipulation with
  language models.
\newblock In \emph{Proceedings of the 7th Conference on Robot Learning (CoRL)},
  volume 229, pages 540--562. PMLR, 2023.

\bibitem[Huang et~al.(2025)Huang, Wang, Li, et~al.]{huang2025rekep}
W.~Huang, C.~Wang, Y.~Li, et~al.
\newblock {ReKep}: Spatio-temporal reasoning of relational keypoint constraints
  for robotic manipulation.
\newblock In \emph{Proceedings of the 8th Conference on Robot Learning (CoRL)},
  volume 270, pages 4573--4602. PMLR, 2025.

\bibitem[Tan et~al.(2026)Tan, Co, Xu, et~al.]{tan2026actionsketcher}
H.~Tan, P.~Co, Y.~Xu, et~al.
\newblock {Action-Sketcher}: From reasoning to action via visual sketches for
  robotic manipulation.
\newblock In \emph{Proceedings of the IEEE/CVF Conference on Computer Vision
  and Pattern Recognition (CVPR)}, pages 22433--22444, 2026.

\bibitem[Guo et~al.(2026)Guo, Mo, Wang, et~al.]{guo2026robodawn}
M.~H. Guo, Z.~H. Mo, J.~J. Wang, et~al.
\newblock Transferring the intelligence of {VLMs} to robotic control.
\newblock \emph{arXiv preprint arXiv:2609.22966}, 2026.

\bibitem[Li et~al.(2026{\natexlab{a}})Li, Song, Wu, et~al.]{li2026motormind}
B.~Li, S.~Song, Y.~Wu, et~al.
\newblock {MotorMind}: Scaffolding general vision language models for zero-shot
  robot manipulation.
\newblock \emph{arXiv preprint arXiv:2609.38078}, 2026{\natexlab{a}}.

\bibitem[Yi et~al.(2026)Yi, Zhang, Zhou, et~al.]{yi2026easg}
J.~Yi, S.~Zhang, Z.~Zhou, et~al.
\newblock {VLMs} are native action models: Unleashing the manipulation
  capabilities of {VLMs} with explicit action-space grounding.
\newblock \emph{arXiv preprint arXiv:2610.12832}, 2026.

\bibitem[Lee et~al.(2026{\natexlab{a}})Lee, Baek, Kim, et~al.]{lee2026robotuse}
J.~Lee, I.~Baek, S.~Kim, et~al.
\newblock {RobotUse}: Allocating computation, context, and decisions.
\newblock \emph{arXiv preprint arXiv:2610.04929}, 2026{\natexlab{a}}.

\bibitem[Chen et~al.(2026{\natexlab{d}})Chen, Bagherieh, Balaji,
  et~al.]{chen2026amp1}
C.~Chen, O.~Bagherieh, N.~N.~A. Balaji, et~al.
\newblock On agentic manipulation policies.
\newblock \emph{arXiv preprint arXiv:2611.09892}, 2026{\natexlab{d}}.

\bibitem[Lee et~al.(2026{\natexlab{b}})Lee, Dennler, Sucholutsky,
  et~al.]{lee2026flex}
A.~Lee, N.~Dennler, I.~Sucholutsky, et~al.
\newblock Flexible language-guided representation editing for adaptive robot
  behavior.
\newblock \emph{arXiv preprint arXiv:2610.28893}, 2026{\natexlab{b}}.

\bibitem[Tang et~al.(2026)Tang, Gao, Pan, et~al.]{tang2026seam}
W.~Tang, J.~Gao, J.~H. Pan, et~al.
\newblock Rethinking intermediate representation for {VLM}-based robot
  manipulation.
\newblock In \emph{Proceedings of the IEEE/CVF Conference on Computer Vision
  and Pattern Recognition (CVPR)}, pages 29652--29662, 2026.

\bibitem[Yu et~al.(2023)Yu, Gileadi, Fu, et~al.]{yu2023l2r}
W.~Yu, N.~Gileadi, C.~Fu, et~al.
\newblock Language to rewards for robotic skill synthesis.
\newblock In \emph{Proceedings of the 7th Conference on Robot Learning (CoRL)},
  volume 229, pages 374--404. PMLR, 2023.

\bibitem[Curtis et~al.(2025)Curtis, Kumar, Cao, et~al.]{curtis2025proc3s}
A.~Curtis, N.~Kumar, J.~Cao, et~al.
\newblock Trust the {PROC3S}: Solving long-horizon robotics problems with
  {LLMs} and constraint satisfaction.
\newblock In \emph{Proceedings of the 8th Conference on Robot Learning (CoRL)},
  volume 270, pages 1362--1383. PMLR, 2025.

\bibitem[Cicek et~al.(2026)Cicek, Er, and Oguz]{cicek2026coral}
B.~Cicek, M.~K. Er, and O.~S. Oguz.
\newblock {CoRAL}: Contact-rich adaptive {LLM}-based control for robotic
  manipulation.
\newblock In \emph{Proceedings of Robotics: Science and Systems (RSS)}, 2026.
\newblock \doi{10.15607/RSS.2026.XXII.054}.

\bibitem[Lu et~al.(2026)Lu, Nguyen, Wang, et~al.]{lu2026oap}
Z.~Lu, T.~G.~H. Nguyen, F.~Wang, et~al.
\newblock Objectives as policies: Vision-language model cost programs for
  contact-rich manipulation.
\newblock \emph{arXiv preprint arXiv:2611.18298}, 2026.

\bibitem[Collins et~al.(2024)Collins, Houff, Tan,
  et~al.]{collins2024forcesight}
J.~A. Collins, C.~Houff, Y.~L. Tan, et~al.
\newblock {ForceSight}: Text-guided mobile manipulation with visual-force
  goals.
\newblock In \emph{Proceedings of the IEEE International Conference on Robotics
  and Automation (ICRA)}, pages 10874--10880, 2024.
\newblock \doi{10.1109/ICRA57147.2024.10611210}.

\bibitem[Yu et~al.(2025)Yu, Liu, Yu, et~al.]{yu2025forcevla}
J.~Yu, H.~Liu, Q.~Yu, et~al.
\newblock {ForceVLA}: Enhancing {VLA} models with a force-aware {MoE} for
  contact-rich manipulation.
\newblock In \emph{Advances in Neural Information Processing Systems
  (NeurIPS)}, volume~38, 2025.
\newblock \doi{10.52202/085713-3124}.

\bibitem[Xue et~al.(2025)Xue, Ren, Chen, et~al.]{xue2025rdp}
H.~Xue, J.~Ren, W.~Chen, et~al.
\newblock Reactive diffusion policy: Slow-fast visual-tactile policy learning
  for contact-rich manipulation.
\newblock In \emph{Proceedings of Robotics: Science and Systems (RSS)}, 2025.
\newblock \doi{10.15607/RSS.2025.XXI.052}.

\bibitem[Xu et~al.(2025)Xu, Xu, Xu, et~al.]{xu2025flow}
M.~Xu, Z.~Xu, Y.~Xu, et~al.
\newblock Flow as the cross-domain manipulation interface.
\newblock In \emph{Proceedings of the 8th Conference on Robot Learning (CoRL)},
  volume 270, pages 2475--2499. PMLR, 2025.

\bibitem[Li et~al.(2026{\natexlab{b}})Li, Kim, Bai, et~al.]{li2026vera}
S.~L. Li, E.~Kim, X.~Bai, et~al.
\newblock Turning video models into generalist robot policies.
\newblock \emph{arXiv preprint arXiv:2605.27817}, 2026{\natexlab{b}}.

\bibitem[Liao et~al.(2026)Liao, Shao, Long, et~al.]{liao2026supermimic}
Q.~Liao, Y.~Shao, J.~Long, et~al.
\newblock {SuperMimic}: Scaling humanoid whole-body control with one
  differentiable world model.
\newblock In \emph{Proceedings of the 10th Conference on Robot Learning
  (CoRL)}, 2026.

\bibitem[Shi et~al.(2024)Shi, Hu, Zhao, et~al.]{shi2024yell}
L.~X. Shi, Z.~Hu, T.~Z. Zhao, et~al.
\newblock Yell at your robot: Improving on-the-fly from language corrections.
\newblock In \emph{Proceedings of Robotics: Science and Systems (RSS)}, 2024.
\newblock \doi{10.15607/RSS.2024.XX.025}.

\bibitem[Zhou et~al.(2025)Zhou, Su, Chi, et~al.]{zhou2025cam}
E.~Zhou, Q.~Su, C.~Chi, et~al.
\newblock {Code-as-Monitor}: Constraint-aware visual programming for reactive
  and proactive robotic failure detection.
\newblock In \emph{Proceedings of the IEEE/CVF Conference on Computer Vision
  and Pattern Recognition (CVPR)}, pages 6919--6929, 2025.

\bibitem[Duan et~al.(2025)Duan, Pumacay, Kumar, et~al.]{duan2025aha}
J.~Duan, W.~Pumacay, N.~Kumar, et~al.
\newblock {AHA}: A vision-language-model for detecting and reasoning over
  failures in robotic manipulation.
\newblock In \emph{Proceedings of the International Conference on Learning
  Representations (ICLR)}, 2025.

\bibitem[Guo et~al.(2024)Guo, Wang, Zha, et~al.]{guo2024doremi}
Y.~Guo, Y.~J. Wang, L.~Zha, et~al.
\newblock {DoReMi}: Grounding language model by detecting and recovering from
  plan-execution misalignment.
\newblock In \emph{Proceedings of the IEEE/RSJ International Conference on
  Intelligent Robots and Systems (IROS)}, pages 12124--12131, 2024.
\newblock \doi{10.1109/IROS58592.2024.10802284}.

\bibitem[Kim et~al.(2025{\natexlab{b}})Kim, Im, Kim, Lim, and Lee]{kim2025mppi}
D.~Kim, E.~Im, Y.~Kim, M.~Lim, and Y.~Lee.
\newblock Single-instance sampling for computationally efficient and accurate
  real-time task space {MPPI} control.
\newblock \emph{IEEE Transactions on Robotics}, 41:\penalty0 6327--6344,
  2025{\natexlab{b}}.
\newblock \doi{10.1109/TRO.2025.3626660}.

\end{thebibliography}

\end{document}